\pdfoutput=1
\documentclass{article}
\usepackage[dblblindworkshop, final]{neurips_2026}
\workshoptitle{Personalized, Aligned, Long-Term Memory for AI Systems (PALM)}
\usepackage[utf8]{inputenc}
\usepackage[T1]{fontenc}
\usepackage{hyperref}
\usepackage{url}
\usepackage{booktabs}
\usepackage{amsfonts}
\usepackage{amsmath,amssymb}
\usepackage{nicefrac}
\usepackage{microtype}
\usepackage{xcolor}
\usepackage{graphicx}
\usepackage{enumitem}
\graphicspath{{figs/}}
\newcommand{\takeaway}[1]{\vspace{2pt}\noindent\emph{Takeaway: #1}}

\title{Equip, Don't Replace: Query-Time Memory Organisation\\with Retrieval as a Tool}
\author{%
  Kuanyan Zhu \\ University of Cambridge \\ \texttt{kz345@cam.ac.uk} \And
  Jingbiao Mei \\ University of Cambridge \\ \texttt{jm2245@cam.ac.uk} \And
  Bill Byrne \\ University of Cambridge \\ \texttt{wjb31@cam.ac.uk}
}

\begin{document}
\maketitle

\begin{abstract}
A personal AI assistant must answer questions whose evidence lies
scattered across years of its user's photographs, videos, and emails.
On ATM-Bench, the first benchmark for this setting, state-of-the-art
memory systems obtain answer-quality scores (QS) below 20, as assessed by the
benchmark's LLM judge, on such multi-evidence
questions.
 We show the
bottleneck is not retrieval alone. Our hybrid, query-adaptive retriever
sets a new state of the art on both benchmark splits. LLM agents that
replace it fail at search itself. Even oracle retrieval leaves most
multi-evidence questions unanswered, indicating that answer generation
falls short as well. We therefore equip rather than replace.
\textsc{REMMI} is an agent that organises relevant memory into events
at question time, calling the optimised retriever as a tool alongside
its own search. \textsc{REMMI} raises multi-evidence QS from
32.8 to 49.8 with a strong agent model (Hard split,
$n{=}31$; three runs per configuration), while reducing
tokens per QS point by roughly
30\%.
 Our results yield a placement principle: retrieval
pipelines are suited to finding single pieces of evidence, agents to
composing many, and tool use connects the two.
Code is available at \url{https://github.com/Lancel0tz/REMMI}.
\end{abstract}

\section{Introduction}\label{sec:intro}

Consider a question that a personal assistant should be able to answer:
``which restaurant did we go to after the hike in Porto?'' The evidence
is scattered across multiple sources: photographs place the hike, and a booking email names the
restaurant. Answering requires finding both in a
memory corpus of tens of
thousands of items, recognising that they belong to the same episode, and
composing them. Personal AI assistants face such questions constantly,
over memory corpora that grow for
years~\citep{lewis2020rag,maharana2024locomo}.
ATM-Bench~\citep{atmbench2026} is the first benchmark for this setting.
It provides several years of one persona's emails, photographs, and
videos, with questions in two splits: \emph{Standard} questions,
answerable mostly from a single evidence item, and \emph{Hard}
questions, which require several items scattered across the
 corpus and across time. Existing systems fail badly on Hard. The best published
memory system reaches 13.7 on the benchmark's answer-quality score
(QS), and no published system exceeds 20.

Existing systems approach the problem by spending computation
differently, and fall into two families. \emph{RAG
(retrieval-augmented generation) systems} spend it at query time or
barely at all: they retrieve over the \emph{flat} corpus (the items
as stored, with no added structure) by embedding
similarity~\citep{karpukhin2020dpr}, or let an LLM direct its own
retrieval~\citep{asai2023selfrag}. None has been paired with a fully
optimised \emph{hybrid} retriever (one that combines several
retrieval signals) on this benchmark, so how far retrieval alone can
go is unknown. \emph{Memory systems} spend it at \emph{ingestion}
time---when raw data is converted into stored memory items, before
any question arrives---building linked or hierarchical structure over
the whole corpus~\citep{xu2025amem,memoryos2025}. But these
structures were designed for and evaluated on multi-session dialogue,
where memory arrives pre-segmented into conversations; whether they
transfer to a multi-source personal corpus spanning years is
untested. This paper puts one question to each family under
controlled conditions, with the answering model (the
\emph{answerer}) held fixed: how far
does optimised retrieval alone go, and what organisation does
personal data actually need?

Our study proceeds in three steps, each step ruling out one
explanation for the failure. First, we push retrieval to its limit
(\S\ref{sec:motivating}): if Hard questions fail merely because
retrieval is under-optimised, optimising it should close the gap.
It does not. The resulting hybrid, query-adaptive pipeline (its
fusion weights set per query) sets a new
state of the art on both splits of the public leaderboard, yet on
Hard more than half of the ground-truth (\emph{gold}) evidence still
goes unretrieved (top-10 recall, R@10, of 42.0) and QS stays below
20. Second, if the pipeline's fixed
design is the limit, agency should beat it: we investigate whether
LLM agents can do better, and find two negative results. Three
reasonable agentic designs that \emph{replace} parts of the pipeline
all score below the hybrid pipeline in the reported comparisons.
Moreover, the answerer reaches only 40.1 QS on Hard
even under \emph{oracle} retrieval, where the gold evidence is handed
to it directly: the binding constraint is not finding
evidence but composing it. Third, we act on this diagnosis (\S\ref{sec:method}). We build
\textsc{REMMI} (\emph{Reassembling Episodic and Multimodal Memories
for Inquiry}), an agent that organises the relevant slice of memory
into events at question time, and give it the optimised retriever as a
callable tool alongside its native search (the text-search and
file-reading commands of its own working environment). The agent
supplies what the
pipeline lacks (iterative evidence composition), and the pipeline
supplies what the agent lacks (reliable search). We organise
memory into \emph{events} because the diagnosis identifies composition
as the missing step: multi-evidence questions require grouping items
that belong to the same episode and ordering them in time, which is
exactly the view an event timeline provides. The choice of tool
follows the same logic: the hybrid pipeline already treats time and
location as first-class retrieval signals
(\S\ref{sec:retrieval-pilot}), and time and place are the anchors by
which events cohere, so the organiser and its search tool share one
intuition---personal memory is structured by when and where things
happened.

This \emph{equipment, not replacement} design works. Over three replicate runs on Hard,
\textsc{REMMI} lifts QS from 32.8 to 49.8 and reduces tokens spent
per QS point by 30\% under the strong agent model
(\texttt{gpt-5.5}), which serves as both organiser and answerer; its
\emph{scaffolded} variant (the same agent under mandated tool use and
stricter answer discipline) lifts the weak model
(\texttt{gpt-5-mini}) from 18.3 to 30.5 at 32\% fewer tokens per QS
point (\S\ref{sec:experiments}).

Our contributions are:
\begin{itemize}[leftmargin=1.6em,itemsep=1pt,topsep=2pt]
\item a state-of-the-art hybrid retrieval system for personal memory
question answering (QA), first on both splits of the public ATM-Bench leaderboard among
Memory and RAG systems (\S\ref{sec:retrieval-pilot});
\item a controlled negative result on agents that replace retrieval,
with a trace-level diagnosis, and an oracle-gap analysis showing that
multi-evidence \emph{aggregation}, not ranking, caps pipeline
performance on Hard (\S\ref{sec:agents-pilot}--\S\ref{sec:bottleneck});
\item a replicated design-space study of event-based memory
organisation (\emph{when} to organise $\times$ \emph{how} to define
events $\times$ \emph{which tools} the agent may call), under both a
weak and a strong agent model (\S\ref{sec:main-results});
\item \textsc{REMMI} and its
scaffolded variant, tool-equipped
organisation agents that are each the best system for their agent-model
class, exposing a division-of-labour principle: organisation depth
should be provisioned to model capability (\S\ref{sec:main-results}).
\end{itemize}

\section{Related work}\label{sec:related}

\textbf{Long-term memory benchmarks.} Evaluations of assistant memory
first concentrated on multi-session
dialogue~\citep{xu2022goldfish,maharana2024locomo,wu2025longmemeval}.
Dialogue arrives pre-segmented into sessions, so an organisation of
memory is largely given in advance. Multimodal settings such as
Ego4D~\citep{grauman2022ego4d} and OmniQuery~\citep{li2025omniquery}
show that realistic personal queries instead require integrating
context scattered across interconnected memories.
ATM-Bench~\citep{atmbench2026} is, to our knowledge, the first
benchmark to combine multiple sources, multiple modalities, and
personalised referential queries over a multi-year horizon, with a
fixed three-stage evaluation harness (ingestion, retrieval, answer
generation).

\textbf{Memory systems.} Existing systems can be classified by the
structure they build over the corpus and when they
build it: flat
stores~\citep{lewis2020rag,mem0}; tiered, recency-structured
stores~\citep{packer2023memgpt,memoryos2025,zhong2024memorybank};
linked and graph
stores~\citep{xu2025amem,gutierrez2024hipporag,gutierrez2025hipporag2,edge2024graphrag};
and hierarchical summary
stores~\citep{sarthi2024raptor,chang2026scrapmem}. The tiered,
linked, and flat memory systems in this line grew out of
multi-session dialogue, where session boundaries pre-segment memory;
ATM-Bench's multi-source, multi-year stream offers no such given
segmentation. All of them fix
their structure \emph{before any query is observed} and pay the
structuring cost over the entire corpus. The cost is not obviously
repaid: on ATM-Bench, A-Mem's linked variant underperforms its own flat
variant at roughly ten times the encoding
cost~\citep{atmbench2026}. Absent from this design space is structure
assembled \emph{at answer time}, conditioned on the query, over only
the region of the corpus the query concerns; this regime is suggested by
the cue-driven character of human episodic
recall~\citep{tulving1983elements,zacks2007segmentation,pink2025episodic}.

\textbf{Agentic retrieval and tool use.} A parallel line of work
replaces fixed retrieval with LLM agency at answer
time~\citep{yao2023react,asai2023selfrag,press2023selfask,trivedi2023ircot}.
Reported gains are typically measured against untuned single-channel
baselines on entity-centric text benchmarks. The tool-use
framing~\citep{schick2023toolformer} is central to our work: we expose
an entire optimised retrieval pipeline to an organisation agent as a
single callable tool. To our knowledge, the distinction between an
agent \emph{replacing} a retrieval component and an agent
\emph{invoking} it as a tool has not been examined in the
memory-systems literature; we treat it as the decisive design choice.

\section{Task and evaluation setup}\label{sec:setup}

\textbf{Task.} ATM-Bench provides roughly four years of one persona's
data: 6{,}741 emails, 3{,}759 images, and 533 videos, totalling
11{,}033 memory items. Each question is annotated with a reference
answer and gold memory items. The \textbf{Standard} split has
1{,}013 predominantly single-evidence questions. The \textbf{Hard}
split has 31 multi-hop questions that require 6.3 evidence items on
average, spanning up to 933 days. We adopt the benchmark's structured
\emph{Schema-Guided Memory} (SGM) ingestion throughout: every artefact
becomes a key--value memory item carrying its timestamp, location,
captions, and extracted text.

\textbf{Metrics.} Following the benchmark's evaluation
protocol, we use \emph{QS}, the benchmark's
answer-quality score: an LLM judge (\texttt{gpt-5-mini}) scores each answer against the human reference
under rules specific to each
of the benchmark's three question types (Open-ended, Recall-list, and
Number), and QS is the mean judgement over all questions in a split,
as a percentage. \emph{Recall@10} (R@10) is the fraction of a question's
gold evidence among the top-10 retrieved items, matching the answerer's
context budget. We additionally report billed tokens per question and
\emph{total tokens per QS point}, our summary cost-effectiveness
figure.

\textbf{Controls.} The memory representation is held fixed in every
experiment: all systems operate over the identical SGM memory items
produced by a single ingestion pass, so differences between systems
are attributable to retrieval, organisation, and answering rather than
to what was stored.
Retrieval-side comparisons (\S\ref{sec:retrieval-pilot}) use a fixed answerer,
\mbox{Qwen3-VL-8B}, the leaderboard reference, so that QS
differences are attributable to retrieval. Organisation experiments
(\S\ref{sec:experiments}) instead treat the agent model as a controlled
factor: every system runs under both a weak (\texttt{gpt-5-mini}) and a
strong (\texttt{gpt-5.5}) model. In query-time organisation modes, the selected
model performs both organisation and answering. A single semantic
index, precomputed by \texttt{gpt-5-mini}, is shared across the two
answering-model conditions for static organisation.

\textbf{Statistics.} Every organisation system is run three times
independently and reported as mean~$\pm$~sd. Standard-split effects use
per-question paired bootstrap tests for QS and paired sign-flip
permutation tests for R@10 ($10^4$ resamples). Hard-split effects,
where $n{=}31$ makes split-level significance inherently weak, use
per-question paired comparisons over three-run means with a paired
bootstrap over questions; we report win/loss/tie counts with confidence
intervals.

\section{Motivating study: strong retrieval is not enough}
\label{sec:motivating}

Before building an agent, we establish what classical retrieval can and
cannot do. This section reports three results that jointly motivate our
method: retrieval can be pushed to a new state of the art
(\S\ref{sec:retrieval-pilot}); agents that replace it do worse
(\S\ref{sec:agents-pilot}); and the remaining error is not a retrieval
problem at all (\S\ref{sec:bottleneck}).

\subsection{A state-of-the-art retrieval pipeline}
\label{sec:retrieval-pilot}

\begin{table}[t]
\centering
\caption{Main retrieval results under the fixed Qwen3-VL-8B answerer,
sorted by Standard QS. Baselines as on the public leaderboard (version
of 7~August~2026;
MemPalace~\citep{mempalace2026}, ScrapMem~\citep{chang2026scrapmem},
Self-RAG~\citep{asai2023selfrag}, MemoryOS~\citep{memoryos2025},
A-Mem~\citep{xu2025amem}, HippoRAG2~\citep{gutierrez2025hipporag2},
mem0~\citep{mem0}); `---' = not reported by the submitter. Our
Standard-split gains over the locally reproduced ATM-RAG baseline are
significant (best configuration: $\Delta$QS $+10.60$, 95\% CI
$[+8.01,+13.25]$; $\Delta$R@10 $+15.22$\,pp, $p<10^{-4}$).}
\label{tab:main}
\small
\begin{tabular}{@{}llrrrr@{}}
\toprule
& & \multicolumn{2}{c}{Standard} & \multicolumn{2}{c}{Hard} \\
\cmidrule(lr){3-4}\cmidrule(lr){5-6}
System & Type & QS$\uparrow$ & R@10$\uparrow$ & QS$\uparrow$ & R@10$\uparrow$ \\
\midrule
\textbf{Ours (hybrid)} & RAG & \textbf{60.3} & \textbf{83.3} & \textbf{19.2} & \textbf{42.0} \\
MemPalace & Memory & 56.8 & 76.4 & 9.7 & 28.3 \\
ScrapMem & Memory & 52.5 & 70.3 & --- & --- \\
ATM-RAG (benchmark ref.) & RAG & 51.0 & 68.7 & 13.8 & 30.4 \\
Self-RAG & RAG & 50.3 & 68.7 & --- & --- \\
MemoryOS & Memory & 47.2 & 59.2 & 13.7 & 32.7 \\
A-Mem & Memory & 44.8 & 66.4 & 9.9 & 31.7 \\
HippoRAG2 & RAG & --- & --- & 9.4 & 31.9 \\
mem0 & Memory & --- & --- & 9.2 & 23.7 \\
\midrule
\emph{Oracle ceiling} & --- & \emph{78.2} & --- & \emph{40.1} & --- \\
\bottomrule
\end{tabular}
\end{table}

Personal memory queries mix semantic content with hard referential
anchors: dates, places, names, amounts. No single retrieval mechanism
captures all of these, so we retrieve with four channels over SGM
items: metadata filtering over time and location fields;
BM25~\citep{robertson2009bm25} for exact terms; a dense dual encoder
for semantic similarity; and CLIP-style text-to-image
matching~\citep{radford2021clip} for visually grounded queries. The
four ranked lists are fused with weighted reciprocal-rank
fusion~\citep{cormack2009rrf}. A lightweight rule-based router adapts
the fusion weights per query, for example raising the vision weight
only when the query contains visual hints. The fused top-20 candidates
are reranked by Qwen3-Reranker-4B~\citep{qwen3embedding}, keeping the
top-10. Channel weights are tuned by Bayesian optimisation against
R@10; we note that the frozen configurations maximise recall on the
reporting splits themselves, and that every comparison in
\S\ref{sec:experiments} holds them fixed, so no later conclusion
depends on this tuning.

Table~\ref{tab:main} shows the outcome. The full pipeline is first
among Memory and RAG systems on both splits, on both QS and R@10. On
Hard it more than doubles the benchmark's dense-only reference
configuration (8.4 $\rightarrow$ 19.2 QS).

\takeaway{classical retrieval, made hybrid and query-adaptive, is a
strong floor; any agentic proposal must beat it under matched
conditions.}

\subsection{Agents that replace the pipeline lose to it}
\label{sec:agents-pilot}

A natural criticism of \S\ref{sec:retrieval-pilot} is that the fixed
pipeline itself is the limiting design. We test this directly. Three
LLM-agentic designs, one per pattern from \S\ref{sec:related}, are
compared against the pipeline under the same fixed answerer and context
budget: an \emph{autonomous retrieval agent}, which replaces the
pipeline entirely and searches the corpus itself; an \emph{LLM router}
(Qwen3-14B), which replaces only the rule-based routing, emitting
per-query channel weights as JSON; and \emph{query decomposition},
which splits multi-evidence questions into sub-queries executed by the
pipeline. Table~\ref{tab:agents}
(Appendix~\ref{app:tables}) provides a diagnostic comparison of the
reported systems; it does not establish which search behaviours
account for their performance differences.

In the single-pass Hard results, the autonomous variants score
0.0--2.5 QS at 8--14B, at 14--1{,}000 times the baseline token cost.
The router has lower QS than the hybrid baseline, while decomposition
slightly improves Hard retrieval recall but does not yield a clear
answer-quality gain. At 27B scale, the reported autonomous system averages
38.6 QS over three runs at 40--48$\times$ the baseline cost.

\takeaway{At 8--14B scale, the evaluated autonomous systems have
lower QS than the hybrid baseline. The 27B system achieves higher QS
at substantially greater token cost. These observations motivate
integrating retrieval within the agent's workflow.}

\subsection{The bottleneck is aggregation, not ranking}
\label{sec:bottleneck}

Handing the ground-truth evidence directly to the fixed answerer
yields only 40.1 QS on Hard (Table~\ref{tab:main}, last row). Even
perfect retrieval therefore leaves nearly 60\% of the available score
unrealised, while our pipeline already places a substantial fraction
of the gold evidence in context (42.0 R@10). The remaining failure
lies \emph{after} retrieval: six evidence items scattered through a
ten-item context, spanning up to 933 days, must be temporally ordered,
cross-referenced, and jointly reasoned over. A ranked list, however
well ranked, does not do any of this. Trace-level analysis in
\S\ref{sec:analysis} confirms the diagnosis at the level of individual
questions: on Hard's Number questions, every wrong answer is produced
with the gold evidence already in context.

\takeaway{on Hard, something must decide what evidence a question
needs, gather it iteratively, and assemble it for the answerer. That
is an agent's job; the next section builds the agent.}

\section{\textsc{REMMI}: query-time organisation with retrieval as a
tool}\label{sec:method}

\begin{figure}[t]
\centering
\includegraphics[width=\textwidth]{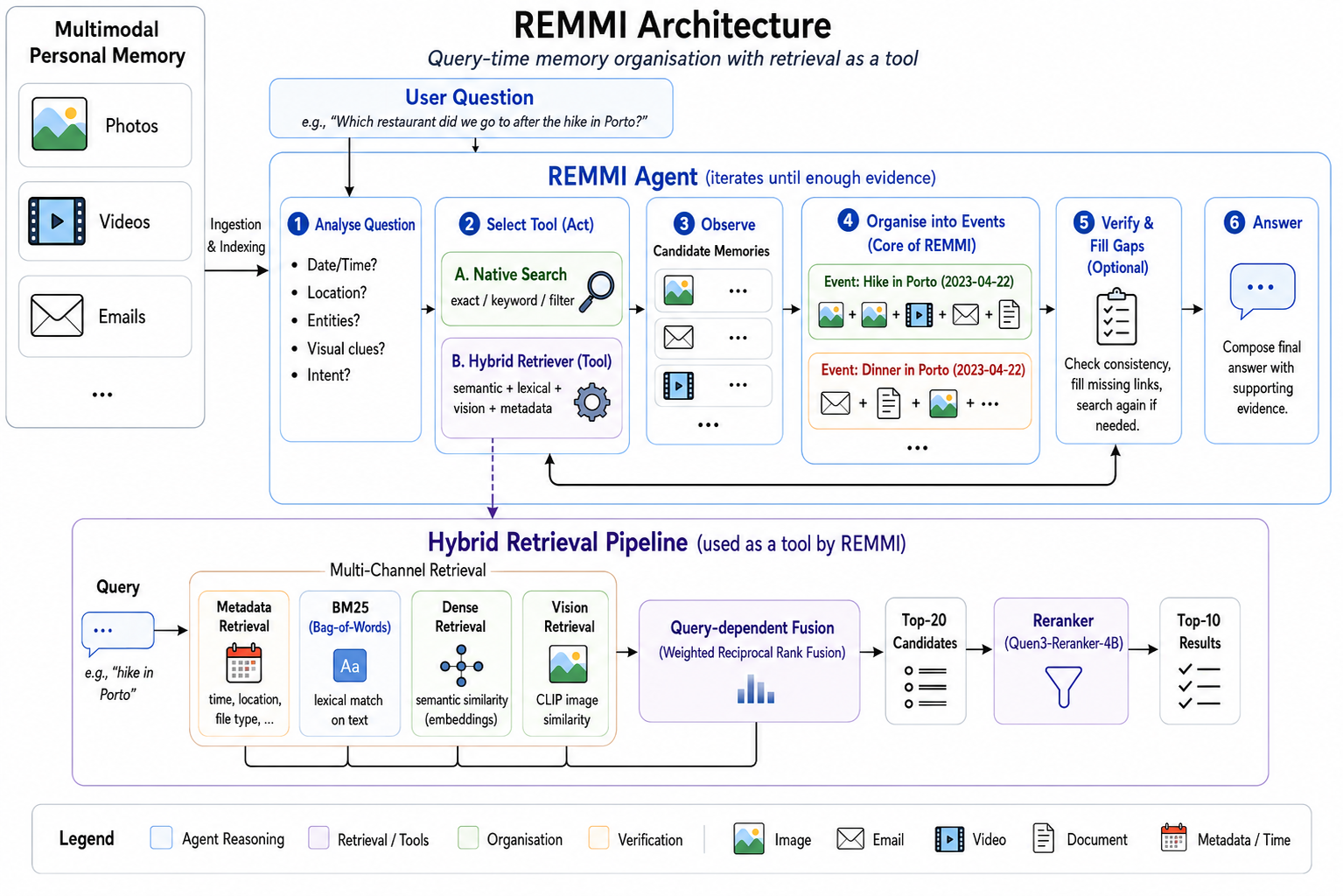}
\caption{\textsc{REMMI}. Top: the agent loop. Given a question, the
agent (1) analyses its anchors, (2) chooses at each step between native
search and the frozen hybrid retriever exposed as a callable tool, (3)
organises what it finds into events, and (4) answers from the organised
view, iterating until the evidence is judged sufficient. Bottom: the
retrieval pipeline of \S\ref{sec:retrieval-pilot}, unchanged, serves as
the tool. \textsc{REMMI} leaves tool choice free;
\textsc{REMMI-Scaffold} mandates the tool and adds answer-typing and
verification discipline.}
\label{fig:arch}
\end{figure}

\subsection{A design space for memory organisation}\label{sec:design}

The three findings of \S\ref{sec:motivating} each fix one element of
the design. \S\ref{sec:retrieval-pilot} showed that hybrid retrieval
is the strongest known way to \emph{find} individual evidence items,
and \S\ref{sec:agents-pilot} showed that agents asked to replace it
fail at precisely that job. The pipeline therefore stays, and enters
the design as a callable tool. \S\ref{sec:bottleneck} located the
remaining failure \emph{after} retrieval: evidence arrives as a ranked
list, but answering a Hard question requires recognising which items
belong to the same real-world episode and ordering them in time (6.3
items on average, spanning up to 933 days). An event timeline is the
minimal structure that supplies exactly these two operations, so
building one is what the agent contributes. The design is thus read
off the diagnosis: search remains a pipeline because pipelines won
that comparison; composition falls to an agent because a ranked list
cannot compose; and the structure the agent builds is \emph{events}
because episodic grouping and temporal ordering are the operations
whose absence the oracle gap measured. Tool and structure also share
an intuition: the pipeline's metadata channel already treats time and
location as first-class signals (\S\ref{sec:retrieval-pilot}), and
time and place are precisely the anchors by which events cohere, so
the retriever hands the organiser cues in the vocabulary it organises
by. We map the design space on three axes.

\textbf{When to organise.} \emph{Never} (the flat store);
\emph{statically}, restructuring the whole corpus
once before any queries, which is the choice of every prior structured
system (\S\ref{sec:related}); or \emph{dynamically}, at answer time,
over only the region of the corpus the query
touches.

\textbf{How to define events.} \emph{Heuristically}, by day-gap and
location rules with no LLM calls; or \emph{semantically}, by an LLM
agent that reads candidate items and groups them by narrative
coherence.

\textbf{What the agent may call.} The axis this paper introduces. A
query-time agent may work with only its \emph{native search} (the
text-search and file-reading commands of its working environment), or
it may additionally be \emph{equipped with the optimised retriever of
\S\ref{sec:retrieval-pilot} as a callable tool}, choosing between the
two at each step.

One system occupies each evaluated cell: the flat-store agent baseline;
\texttt{org\_heuristic} and \texttt{org\_static} (static structure,
rules vs.\ LLM); \texttt{org\_hybrid} (a static event index that guides
query-time reading); \texttt{org\_dynamic} (query-time organisation
with native search only); and the two tool-equipped modes below.

\subsection{The \textsc{REMMI} agent}\label{sec:remmi}

\textsc{REMMI} operationalises the third axis
(Figure~\ref{fig:arch}). The prompt mandates an
organise-then-answer workflow: (1)~\emph{analyse} the question's
anchors (dates, places, entities, modalities); (2)~\emph{collect}
candidate items, choosing at each step between native search and the
hybrid retrieval tool (query in, ranked SGM items out);
(3)~\emph{organise} the collected items into a chronological event
timeline in a scratch file; (4)~\emph{answer} from the organised view,
returning to step~2 if the timeline shows gaps. Nothing about the
retriever changes: the same frozen configuration moves from being the
pipeline to being a tool inside the agent's loop.

The system has two operating modes. \textsc{REMMI}, the primary mode,
offers the retrieval tool as explicitly \emph{optional}: the agent
chooses its own instruments. \textsc{REMMI-Scaffold} keeps the same
organise-then-answer core but \emph{mandates} the tool for all
discovery, and adds three discipline layers: tool-usage rules (batched
queries, compact record inspection of projected SGM fields), answer-format typing (identifier
lists, bare numbers, or prose, matched to the question type), and a
verification pass before answering. The scaffold is designed for
weaker agent models, which we find need procedure more than freedom
(\S\ref{sec:main-results}).

\section{Experiments}\label{sec:experiments}

\subsection{Setup}\label{sec:exp-setup}

\textbf{Systems.} We evaluate the seven systems of \S\ref{sec:design}
on the Hard split. The \emph{flat-store baseline} is the same agent
loop over the unorganised corpus, with native
search only and no
organisation instructions; every gain over it is attributable to
organisation, to tools, or to both.

\textbf{Models and replication.} Every system runs under the weak
(\texttt{gpt-5-mini}) and the strong (\texttt{gpt-5.5}) agent model.

For \texttt{org\_static} and \texttt{org\_hybrid}, all runs reuse
a single semantic index precomputed by \texttt{gpt-5-mini}; the
heuristic index is deterministic. Replication therefore captures
variation in answering runs with offline indices held fixed.
Every configuration is run three times independently; we report
mean~$\pm$~sd, and $\Delta$ denotes the difference of means against
the flat-store baseline. Scoring follows \S\ref{sec:setup}.

\begin{table}[t]
\centering
\caption{Memory organisation on ATM-Bench-Hard: means over three
independent runs ($\pm$1\,sd on QS); $\Delta$ against the flat-store
baseline; Tok/pt = total tokens per QS point (lower is better). Full
tables with per-type scores and abstention rates are in
Appendix~\ref{app:tables}.}
\label{tab:org}
\small
\begin{tabular}{@{}lrrrrrr@{}}
\toprule
& \multicolumn{3}{c}{weak agent (\texttt{gpt-5-mini})} & \multicolumn{3}{c}{strong agent (\texttt{gpt-5.5})} \\
\cmidrule(lr){2-4}\cmidrule(lr){5-7}
System & QS$\uparrow$ & $\Delta$ & Tok/pt$\downarrow$ & QS$\uparrow$ & $\Delta$ & Tok/pt$\downarrow$ \\
\midrule
Flat store (baseline) & $18.3 \pm 1.7$ & --- & 554k & $32.8 \pm 3.4$ & --- & 321k \\
\texttt{org\_heuristic} & $18.3 \pm 2.6$ & $-0.1$ & 682k & $38.9 \pm 7.1$ & $+6.1$ & 230k \\
\texttt{org\_static} & $25.8 \pm 3.5$ & $+7.5$ & 565k & $37.5 \pm 7.7$ & $+4.7$ & 241k \\
\texttt{org\_hybrid} & $25.0 \pm 2.7$ & $+6.6$ & 670k & $30.3 \pm 2.6$ & $-2.5$ & 464k \\
\texttt{org\_dynamic} & $21.8 \pm 1.8$ & $+3.5$ & 707k & $48.8 \pm 3.5$ & $+16.0$ & 277k \\
\textsc{REMMI-Scaffold} & $\mathbf{30.5 \pm 7.0}$ & $\mathbf{+12.1}$ & \textbf{376k} & $44.0 \pm 9.8$ & $+11.2$ & 271k \\
\textsc{REMMI} & $22.7 \pm 3.4$ & $+4.4$ & 589k & $\mathbf{49.8 \pm 5.5}$ & $\mathbf{+17.0}$ & \textbf{225k} \\
\bottomrule
\end{tabular}
\end{table}

\begin{figure}[t]
\centering
\includegraphics[width=0.6\textwidth]{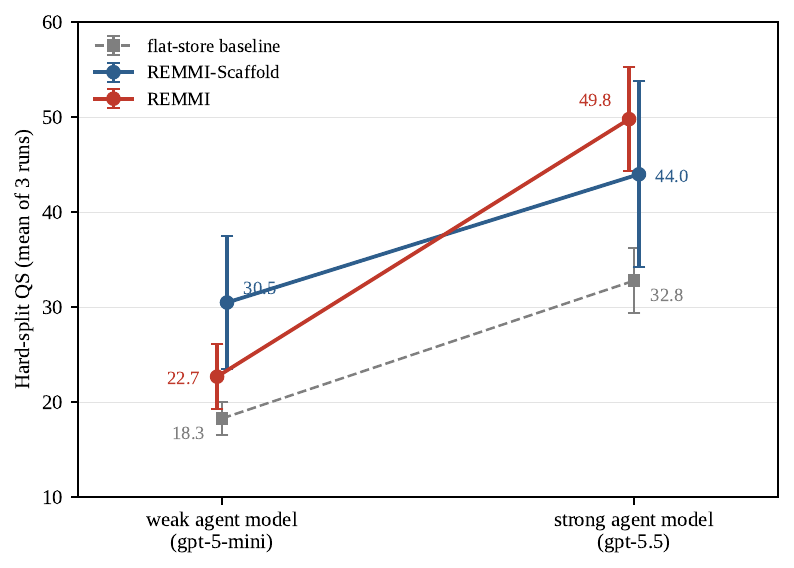}
\caption{Each operating mode is the champion for its agent-model class
(three-run means $\pm$1\,sd). The weak-model side of the reversal is
confirmed by paired analysis; on the strong model the two modes'
intervals overlap and the preference is directional.}
\label{fig:flip}
\end{figure}

\subsection{Main results}\label{sec:main-results}

Table~\ref{tab:org} is our main result. We read it in four steps, from
the losing regimes to the winning one.

\textbf{Query-agnostic structure does not reliably help.} Heuristic
day-gap structure is level with the flat baseline under the weak model
($-0.1$) and inside its own run spread under the strong one
($+6.1 \pm 7.1$). Static semantic structure helps only the weak
answerer ($+7.5$, twice its run sd); for the strong answerer its effect
($+4.7 \pm 7.7$) does not exceed run noise. Structure built before the
question is asked, in other words, is either redundant or noise.

\textbf{Query-conditioned organisation works, but only above a
capability threshold.} \texttt{org\_dynamic} runs the identical design
under both models: it gains $+3.5$ under the weak model but $+16.0$
under the strong one. Below the threshold, the agent's organisation
amounts to noise; above it, organisation is the second-best system in
the comparison.

\textbf{The tool-equipped agent is the best system under both models.}
\textsc{REMMI-Scaffold} lifts the weak model from 18.3 to 30.5 QS;
\textsc{REMMI} lifts the strong model from 32.8 to 49.8. Paired
per-question analysis over three-run means confirms both gains:
$+12.1$ (CI $[+2.7,+23.1]$; 13 wins / 4 losses / 14 ties) and $+17.0$
(CI $[+7.1,+28.2]$; 13/3/15), both intervals excluding zero. Both
modes are also the most token-efficient systems evaluated.

\textbf{Component-wise comparisons.}
Table~\ref{tab:org} supports three complementary comparisons of
query-time organisation, retrieval-tool availability, and the
procedural scaffold.

\emph{(i) Query-time organisation.}
Relative to the flat-store baseline, \texttt{org\_dynamic} adds
query-conditioned organisation while retaining native search as the
only retrieval mechanism. Mean QS increases by 3.5 points under the
weak model and 16.0 under the strong model. The query-agnostic
alternatives exhibit model-dependent benefits: \texttt{org\_static}
achieves higher mean QS than \texttt{org\_dynamic} under the weak
model, whereas
\texttt{org\_dynamic} achieves the highest mean QS among the
organisation-only systems under the strong model.

\emph{(ii) Retrieval-tool availability.}
The comparison between \texttt{org\_dynamic} and \textsc{REMMI}
evaluates the addition of the retrieval tool to the shared
organise-then-answer workflow. Mean QS increases by 0.9 points under
the weak model and 1.0 under the strong model. The strong-model
comparison provides no clear evidence of a quality improvement
(7 wins / 6 losses / 18 ties). Tokens per QS point decrease from
707k to 589k and from 277k to 225k, respectively, indicating improved
token efficiency in these evaluations.

\emph{(iii) Procedural scaffolding.}
\textsc{REMMI-Scaffold} adds a package of prompt-level constraints:
mandatory tool use, answer-format typing, and verification. Relative
to \textsc{REMMI}, its mean QS is 7.8 points higher under the weak
model and 5.8 points lower under the strong model. These mean
contrasts suggest a model-dependent effect of the scaffold; they do
not isolate the contributions of its individual instructions.

These comparisons distinguish organisation, tool availability,
and the scaffold as a package. Event-definition choices are not
independently varied within the query-time configurations, leaving
their contribution unresolved (see Limitations).
Together with the diagnostic results in
\S\ref{sec:agents-pilot}, these findings motivate the proposed
integration of retrieval tools and query-time organisation. The two
studies evaluate different model configurations and do not constitute
a matched comparison of retrieval replacement and tool integration.

\textbf{The two modes are capability-matched.} The weak model does
best when given \textsc{-Scaffold}'s procedure (30.5 vs.\ 22.7; paired
9 wins / 7 losses, $+7.8$), while the strong model does best choosing
its instruments freely (49.8 vs.\ 44.0, within overlapping spreads;
Figure~\ref{fig:flip}). Each mode is the champion for its model class.
Mode selection therefore reduces to a single deployment decision
driven by agent-model strength: scaffolded discipline for weaker
models, free tool choice for stronger ones. Organisation is a division
of cognitive labour between organiser and answerer, and should be
provisioned to capability.

\subsection{Analysis}\label{sec:analysis}

\textbf{The scaffold works through discipline, not tool uptake.} Why
does the mandated mode help weak models? Not by making them use the
tool: traces (Table~\ref{tab:tools}, Appendix~\ref{app:tables}) show
100\% tool adoption in \emph{both} modes under both models, with
direct raw-file scans nearly extinct. The advantage must come from the
discipline that accompanies the mandate: tool-usage rules, answer
typing, and verification, which the traces cannot disentangle further.
One qualification: the discipline raises the weak model's mean by
twelve points while being its most volatile mode (sd 7.0, vs.\
1.7--3.5 unscaffolded). It buys average performance, not run-to-run
reliability.

\textbf{Number questions fail on arithmetic, not access.} Run-to-run
noise concentrates in Open-ended questions (median per-cell sd 8.3,
vs.\ 4.5 for Recall-list and 0.0 for Number). The six Number questions
are almost perfectly stable at 16.7 QS despite receiving the
\emph{most} retrieval-tool calls. Tracing gold-evidence accessibility
explains why: across 36 \textsc{REMMI} question-runs there is not a
single access failure; every wrong answer is produced with the gold
evidence already surfaced in context. The residual bottleneck is
aggregation and arithmetic (summing across items, span arithmetic,
currency handling), which confirms \S\ref{sec:bottleneck} at the level
of individual questions.

\section{Conclusion}\label{sec:conclusion}

On multi-evidence personal memory questions, the agent, not the
retrieval pipeline, is the right primary system, but only when built
correctly. Organisation must be query-conditioned, semantically
defined, and matched to the agent model's capability, and the agent
must be equipped with strong classical retrieval as a tool rather than
left to replace it. The general lesson is a placement principle:
pipelines own single-evidence recall; agents own multi-evidence
composition; agency belongs at the orchestration layer, and classical
retrieval belongs in the tools.

\textbf{Limitations.} All findings are on one benchmark and one
persona. The Hard split is small ($n{=}31$); our paired-replicate
protocol mitigates but cannot remove this. Repeated runs estimate variability within this setting but do not
characterise variation across users, corpus sizes, or modality
compositions. The proposed placement principle therefore remains
subject to validation in additional settings, including complementary
camera-roll benchmarks such as camroll~\citep{nguyen2026camroll}. The capability
interaction is established at two model points.
Although the design space (\S\ref{sec:design}) distinguishes
organisation timing from event definition, the query-time comparisons
do not independently vary event-definition strategies. Their
individual effects therefore remain unquantified.
The mechanistic account of the two
operating modes, though supported by trace analyses, remains partly
interpretive. Code, prompts, and the
reconstructed retrieval configuration specified in
Appendix~\ref{app:retrieval} are available at \url{https://github.com/Lancel0tz/REMMI}.

\bibliographystyle{plainnat}
{\small\bibliography{references}}

@misc{atmbench2026,
  author = {Mei, Jingbiao and Chen, Jinghong and Yang, Guangyu and Hou, Xinyu and Li, Margaret and Byrne, Bill},
  title  = {According to Me: Long-Term Personalized Referential Memory {QA}},
  year   = {2026},
  eprint = {2603.01990},
  archivePrefix = {arXiv},
  note   = {arXiv:2603.01990}
}

@inproceedings{xu2022goldfish,
  author    = {Xu, Jing and Szlam, Arthur and Weston, Jason},
  title     = {Beyond Goldfish Memory: Long-Term Open-Domain Conversation},
  booktitle = {Proceedings of the 60th Annual Meeting of the Association for Computational Linguistics (Volume 1: Long Papers)},
  pages     = {5180--5197},
  year      = {2022}
}

@inproceedings{maharana2024locomo,
  author    = {Maharana, Adyasha and Lee, Dong-Ho and Tulyakov, Sergey and Bansal, Mohit and Barbieri, Francesco and Fang, Yuwei},
  title     = {Evaluating Very Long-Term Conversational Memory of {LLM} Agents},
  booktitle = {Proceedings of the 62nd Annual Meeting of the Association for Computational Linguistics},
  year      = {2024}
}

@inproceedings{wu2025longmemeval,
  author    = {Wu, Di and Wang, Hongwei and Yu, Wenhao and Zhang, Yuwei and Chang, Kai-Wei and Yu, Dong},
  title     = {{LongMemEval}: Benchmarking Chat Assistants on Long-Term Interactive Memory},
  booktitle = {Proceedings of ICLR},
  year      = {2025},
  note      = {arXiv:2410.10813}
}

@inproceedings{li2025omniquery,
  author    = {Li, Jiahao Nick and Zhang, Zhuohao and Ma, Jiaju},
  title     = {{OmniQuery}: Contextually Augmenting Captured Multimodal Memory to Enable Personal Question Answering},
  booktitle = {Proceedings of the CHI Conference on Human Factors in Computing Systems},
  year      = {2025}
}

@inproceedings{grauman2022ego4d,
  author    = {Grauman, Kristen and others},
  title     = {{Ego4D}: Around the World in 3,000 Hours of Egocentric Video},
  booktitle = {Proceedings of CVPR},
  year      = {2022}
}

@inproceedings{xu2025amem,
  author    = {Xu, Wujiang and Liang, Zujie and Mei, Kai and Gao, Hang and Tan, Juntao and Zhang, Yongfeng},
  title     = {{A-MEM}: Agentic Memory for {LLM} Agents},
  booktitle = {Advances in Neural Information Processing Systems},
  year      = {2025},
  note      = {arXiv:2502.12110}
}

@inproceedings{memoryos2025,
  author    = {Kang, Jiazheng and Ji, Mingming and Zhao, Zhe and Bai, Ting},
  title     = {Memory {OS} of {AI} Agent},
  booktitle = {Proceedings of EMNLP},
  year      = {2025},
  note      = {arXiv:2506.06326}
}

@misc{mem0,
  author = {Chhikara, Prateek and Khant, Dev and Aryan, Saket and Singh, Taranjeet and Yadav, Deshraj},
  title  = {Mem0: Building Production-Ready {AI} Agents with Scalable Long-Term Memory},
  year   = {2025},
  eprint = {2504.19413},
  archivePrefix = {arXiv},
  note   = {arXiv:2504.19413}
}

@misc{packer2023memgpt,
  author = {Packer, Charles and Wooders, Sarah and Lin, Kevin and Fang, Vivian and Patil, Shishir G. and Stoica, Ion and Gonzalez, Joseph E.},
  title  = {{MemGPT}: Towards {LLMs} as Operating Systems},
  year   = {2023},
  eprint = {2310.08560},
  archivePrefix = {arXiv},
  note   = {arXiv:2310.08560}
}

@inproceedings{zhong2024memorybank,
  author    = {Zhong, Wanjun and Guo, Lianghong and Gao, Qiqi and Ye, He and Wang, Yanlin},
  title     = {{MemoryBank}: Enhancing Large Language Models with Long-Term Memory},
  booktitle = {Proceedings of the AAAI Conference on Artificial Intelligence},
  volume    = {38},
  pages     = {19724--19731},
  year      = {2024}
}

@inproceedings{gutierrez2024hipporag,
  author    = {Guti{\'e}rrez, Bernal Jim{\'e}nez and Shu, Yiheng and Gu, Yu and Yasunaga, Michihiro and Su, Yu},
  title     = {{HippoRAG}: Neurobiologically Inspired Long-Term Memory for Large Language Models},
  booktitle = {Advances in Neural Information Processing Systems},
  year      = {2024}
}

@inproceedings{gutierrez2025hipporag2,
  author    = {Guti{\'e}rrez, Bernal Jim{\'e}nez and Shu, Yiheng and Qi, Weijian and Zhou, Sizhe and Su, Yu},
  title     = {From {RAG} to Memory: Non-Parametric Continual Learning for Large Language Models},
  booktitle = {Proceedings of ICML},
  year      = {2025},
  note      = {arXiv:2502.14802}
}

@misc{edge2024graphrag,
  author = {Edge, Darren and Trinh, Ha and Cheng, Newman and Bradley, Joshua and Chao, Alex and Mody, Apurva and Truitt, Steven and Metropolitansky, Dasha and Ness, Robert Osazuwa and Larson, Jonathan},
  title  = {From Local to Global: A Graph {RAG} Approach to Query-Focused Summarization},
  year   = {2024},
  eprint = {2404.16130},
  archivePrefix = {arXiv},
  note   = {arXiv:2404.16130}
}

@inproceedings{sarthi2024raptor,
  author    = {Sarthi, Parth and Abdullah, Salman and Tuli, Aditi and Khanna, Shubh and Goldie, Anna and Manning, Christopher D.},
  title     = {{RAPTOR}: Recursive Abstractive Processing for Tree-Organized Retrieval},
  booktitle = {Proceedings of ICLR},
  year      = {2024}
}

@misc{chang2026scrapmem,
  author = {Chang, Jiale and Ren, Yuxiang},
  title  = {{ScrapMem}: A Bio-inspired Framework for On-device Personalized Agent Memory via Optical Forgetting},
  year   = {2026},
  eprint = {2605.03804},
  archivePrefix = {arXiv},
  note   = {arXiv:2605.03804}
}

@article{robertson2009bm25,
  author  = {Robertson, Stephen and Zaragoza, Hugo},
  title   = {The Probabilistic Relevance Framework: {BM25} and Beyond},
  journal = {Foundations and Trends in Information Retrieval},
  volume  = {3},
  number  = {4},
  pages   = {333--389},
  year    = {2009}
}

@inproceedings{karpukhin2020dpr,
  author    = {Karpukhin, Vladimir and O{\u{g}}uz, Barlas and Min, Sewon and Lewis, Patrick and Wu, Ledell and Edunov, Sergey and Chen, Danqi and Yih, Wen-tau},
  title     = {Dense Passage Retrieval for Open-Domain Question Answering},
  booktitle = {Proceedings of EMNLP},
  year      = {2020}
}

@inproceedings{radford2021clip,
  author    = {Radford, Alec and Kim, Jong Wook and Hallacy, Chris and Ramesh, Aditya and Goh, Gabriel and Agarwal, Sandhini and Sastry, Girish and Askell, Amanda and Mishkin, Pamela and Clark, Jack and Krueger, Gretchen and Sutskever, Ilya},
  title     = {Learning Transferable Visual Models From Natural Language Supervision},
  booktitle = {Proceedings of ICML},
  year      = {2021}
}

@inproceedings{cormack2009rrf,
  author    = {Cormack, Gordon V. and Clarke, Charles L. A. and Buettcher, Stefan},
  title     = {Reciprocal Rank Fusion Outperforms {C}ondorcet and Individual Rank Learning Methods},
  booktitle = {Proceedings of SIGIR},
  year      = {2009}
}

@inproceedings{schick2023toolformer,
  author    = {Schick, Timo and Dwivedi-Yu, Jane and Dess{\`\i}, Roberto and Raileanu, Roberta and Lomeli, Maria and Zettlemoyer, Luke and Cancedda, Nicola and Scialom, Thomas},
  title     = {Toolformer: Language Models Can Teach Themselves to Use Tools},
  booktitle = {Advances in Neural Information Processing Systems},
  year      = {2023}
}

@misc{pink2025episodic,
  author = {Pink, Mathis and Wu, Qinyuan and Vo, Vy Ai and Turek, Javier and Mu, Jianing and Huth, Alexander and Toneva, Mariya},
  title  = {Position: Episodic Memory is the Missing Piece for Long-Term {LLM} Agents},
  year   = {2025},
  eprint = {2502.06975},
  archivePrefix = {arXiv},
  note   = {arXiv:2502.06975}
}

@inproceedings{lewis2020rag,
  author    = {Lewis, Patrick and Perez, Ethan and Piktus, Aleksandra and Petroni, Fabio and Karpukhin, Vladimir and Goyal, Naman and K{\"u}ttler, Heinrich and Lewis, Mike and Yih, Wen-tau and Rockt{\"a}schel, Tim and Riedel, Sebastian and Kiela, Douwe},
  title     = {Retrieval-Augmented Generation for Knowledge-Intensive {NLP} Tasks},
  booktitle = {Advances in Neural Information Processing Systems},
  year      = {2020}
}

@inproceedings{yao2023react,
  author    = {Yao, Shunyu and Zhao, Jeffrey and Yu, Dian and Du, Nan and Shafran, Izhak and Narasimhan, Karthik and Cao, Yuan},
  title     = {{ReAct}: Synergizing Reasoning and Acting in Language Models},
  booktitle = {Proceedings of ICLR},
  year      = {2023}
}

@inproceedings{asai2023selfrag,
  author    = {Asai, Akari and Wu, Zeqiu and Wang, Yizhong and Sil, Avirup and Hajishirzi, Hannaneh},
  title     = {Self-{RAG}: Learning to Retrieve, Generate, and Critique through Self-Reflection},
  booktitle = {Proceedings of ICLR},
  year      = {2024}
}

@inproceedings{press2023selfask,
  author    = {Press, Ofir and Zhang, Muru and Min, Sewon and Schmidt, Ludwig and Smith, Noah A. and Lewis, Mike},
  title     = {Measuring and Narrowing the Compositionality Gap in Language Models},
  booktitle = {Findings of EMNLP},
  year      = {2023}
}

@inproceedings{trivedi2023ircot,
  author    = {Trivedi, Harsh and Balasubramanian, Niranjan and Khot, Tushar and Sabharwal, Ashish},
  title     = {Interleaving Retrieval with Chain-of-Thought Reasoning for Knowledge-Intensive Multi-Step Questions},
  booktitle = {Proceedings of the 61st Annual Meeting of the Association for Computational Linguistics},
  year      = {2023}
}

@book{tulving1983elements,
  author    = {Tulving, Endel},
  title     = {Elements of Episodic Memory},
  publisher = {Oxford University Press},
  year      = {1983}
}

@article{zacks2007segmentation,
  author  = {Zacks, Jeffrey M. and Swallow, Khena M.},
  title   = {Event Segmentation},
  journal = {Current Directions in Psychological Science},
  volume  = {16},
  number  = {2},
  pages   = {80--84},
  year    = {2007}
}

@misc{qwen3embedding,
  author = {Zhang, Yanzhao and Li, Mingxin and Long, Dingkun and Zhang, Xin and Lin, Huan and Yang, Baosong and Xie, Pengjun and Yang, An and Liu, Dayiheng and Lin, Junyang and Huang, Fei and Zhou, Jingren},
  title  = {Qwen3 Embedding: Advancing Text Embedding and Reranking Through Foundation Models},
  year   = {2025},
  eprint = {2506.05176},
  archivePrefix = {arXiv},
  note   = {arXiv:2506.05176}
}

@misc{mempalace2026,
  author       = {{MemPalace contributors}},
  title        = {{MemPalace}: Local, verbatim long-term memory for {AI} agents},
  year         = {2026},
  howpublished = {\url{https://github.com/MemPalace/mempalace}},
  note         = {GitHub repository}
}

@misc{nguyen2026camroll,
  author = {Nguyen, Thao and Singh, Krishna Kumar and Kim, Donghyun and Lee, Yong Jae and Li, Yuheng},
  title  = {Personal {AI} Agent for Camera Roll {VQA}},
  year   = {2026},
  note   = {arXiv:2606.05275}
}

\clearpage
\appendix

\section{Full results tables}\label{app:tables}

\begin{table}[h]
\centering
\caption{\textbf{Agentic retrieval configurations and results.}
Agentic alternatives against the hybrid baseline (the pipeline of
\S\ref{sec:retrieval-pilot} without reranking).
The answerer and context budget are fixed across configurations
(Qwen3-VL-8B, \S\ref{sec:setup}). The upper block reports single-pass
results with 8--14B agents; the lower block reports three-run results
with a 27B agent. Retrieval configurations and run counts are listed
explicitly.
Retr. = retrieval available (hyb = hybrid pipeline, +rr = with
reranker, none = agent's own search); Unk = questions answered ``unknown''; In-tok/Q = mean
input tokens per answered question; $\times$base = ratio to baseline.
}
\label{tab:agents}
\small
\setlength{\tabcolsep}{3.5pt}
\begin{tabular}{@{}llllrrrrr@{}}
\toprule
Method & Split & Retr. & Runs & QS & $\Delta$QS & Unk & In-tok/Q & $\times$base \\
\midrule
\multicolumn{9}{@{}l}{\emph{Single-pass evaluation with 8--14B agents}}\\
Hybrid baseline (reference) & Hard & hyb & 1 & 11.59 & --- & 5 & 4{,}871 & 1.0 \\
                        & Std & hyb & 1 & 57.69 & --- & 156 & 3{,}935 & 1.0 \\
\quad + reranker (best) & Hard & +rr & 1 & 20.58 & $+8.98$ & 7 & 10{,}293 & 2.1 \\
                        & Std & +rr & 1 & 60.27 & $+2.58$ & 121 & 4{,}081 & 1.0 \\
Autonomous agent (Qwen3-VL-8B) & Hard & none & 1 & 0.00 & $-11.59$ & 22 & 6{,}713{,}628 & 1061 \\
                         & Std & none & 1 & 3.06 & $-54.63$ & 807 & 1{,}072{,}689 & 225 \\
Autonomous agent (Qwen3-14B) & Hard & none & 1 & 2.51 & $-9.08$ & 21 & 77{,}666 & 17 \\
                         & Std & none & 1 & 9.26 & $-48.43$ & 776 & 51{,}540 & 14 \\
LLM router (Qwen3-14B) & Hard & hyb & 1 & 7.70 & $-3.90$ & 17 & 3{,}935 & 0.8 \\
                         & Std & hyb & 1 & 32.74 & $-24.95$ & 492 & 3{,}597 & 0.9 \\
Query decomposition (Qwen3-14B) & Hard & hyb & 1 & 12.14 & $+0.54$ & 7 & 4{,}706 & 1.0 \\
                         & Std & hyb & 1 & 56.76 & $-0.94$ & 158 & 3{,}944 & 1.0 \\
\midrule
\multicolumn{9}{@{}l}{\emph{Additional evaluation with a 27B agent (three runs)}}\\
Autonomous agent (Qwen3.6-27B) & Hard & none & 3 & 38.61 & $+27.02$ & 0--1 & ${\sim}$208{,}000 & 40--48 \\
\bottomrule
\end{tabular}
\end{table}

\begin{table}[h]
\centering
\caption{Full organisation results on ATM-Bench-Hard with the
\textbf{weak} agent model (\texttt{gpt-5-mini}). Means over three runs
($\pm$1\,sd on QS); N/R/O = QS by question type (Number / Recall-list /
Open-ended); Billed/Q = billed tokens per question.}
\label{tab:full-mini}
\small
\begin{tabular}{@{}lrrcrrr@{}}
\toprule
System & QS$\uparrow$ & $\Delta$QS & N/R/O & Unk\% & Billed/Q & Tok/QS-pt$\downarrow$ \\
\midrule
Flat store (baseline) & $18.3 \pm 1.7$ & --- & 17/36/3 & 26 & 325k & 554k \\
\texttt{org\_heuristic} & $18.3 \pm 2.6$ & $-0.1$ & 17/33/5 & 22 & 398k & 682k \\
\texttt{org\_static} & $25.8 \pm 3.5$ & $+7.5$ & 17/39/18 & 17 & 469k & 565k \\
\texttt{org\_hybrid} & $25.0 \pm 2.7$ & $+6.6$ & 17/42/13 & 17 & 532k & 670k \\
\texttt{org\_dynamic} & $21.8 \pm 1.8$ & $+3.5$ & 11/40/10 & 24 & 499k & 707k \\
\textsc{REMMI-Scaffold} & $\mathbf{30.5 \pm 7.0}$ & $\mathbf{+12.1}$ & 33/37/23 & 15 & 366k & \textbf{376k} \\
\textsc{REMMI} & $22.7 \pm 3.4$ & $+4.4$ & 17/42/8 & 19 & 424k & 589k \\
\bottomrule
\end{tabular}
\end{table}

\begin{table}[h]
\centering
\caption{As Table~\ref{tab:full-mini}, with the \textbf{strong} agent
model (\texttt{gpt-5.5}).}
\label{tab:full-55}
\small
\begin{tabular}{@{}lrrcrrr@{}}
\toprule
System & QS$\uparrow$ & $\Delta$QS & N/R/O & Unk\% & Billed/Q & Tok/QS-pt$\downarrow$ \\
\midrule
Flat store (baseline) & $32.8 \pm 3.4$ & --- & 22/71/3 & 2 & 335k & 321k \\
\texttt{org\_heuristic} & $38.9 \pm 7.1$ & $+6.1$ & 17/75/15 & 0 & 284k & 230k \\
\texttt{org\_static} & $37.5 \pm 7.7$ & $+4.7$ & 17/72/15 & 0 & 284k & 241k \\
\texttt{org\_hybrid} & $30.3 \pm 2.6$ & $-2.5$ & 17/70/0 & 0 & 451k & 464k \\
\texttt{org\_dynamic} & $48.8 \pm 3.5$ & $+16.0$ & 28/71/38 & 0 & 432k & 277k \\
\textsc{REMMI-Scaffold} & $44.0 \pm 9.8$ & $+11.2$ & 33/66/28 & 0 & 369k & 271k \\
\textsc{REMMI} & $\mathbf{49.8 \pm 5.5}$ & $\mathbf{+17.0}$ & 33/73/36 & 0 & 360k & \textbf{225k} \\
\bottomrule
\end{tabular}
\end{table}

\begin{table}[h]
\centering
\caption{Tool usage from agent traces (three runs $\times$ 31 questions
per cell). Adoption = fraction of questions with at least one
retrieval-tool call; remaining columns are mean calls per question;
direct scans are reads of raw corpus files without any search.}
\label{tab:tools}
\small
\begin{tabular}{@{}llrrrr@{}}
\toprule
Model & Mode & Adoption & Search/Q & Inspect/Q & Direct scan/Q \\
\midrule
weak & \textsc{-Scaffold} & 100\% & 5.1 & 3.3 & 0.0 \\
weak & \textsc{REMMI} & 100\% & 4.1 & 2.6 & 0.9 \\
strong & \textsc{-Scaffold} & 100\% & 7.2 & 2.9 & 0.0 \\
strong & \textsc{REMMI} & 100\% & 5.7 & 2.4 & 0.8 \\
\bottomrule
\end{tabular}
\end{table}

\section{Retrieval implementation details}\label{app:retrieval}

The retriever combines metadata, BM25, dense-text, and CLIP
visual retrieval through weighted reciprocal-rank fusion, followed
by reranking. The agent accesses ranked results and record inspection
through \texttt{memory/search.py}; \texttt{--full} expands projected
records without recovering truncated source content. Model identifiers,
fusion weights, routing rules, retrieval budgets, and interface details
are provided in the
\href{https://github.com/Lancel0tz/REMMI/blob/main/agent_systems/HYBRID_RETRIEVAL.md}{repository documentation}.

Fusion weights were tuned on the reporting splits and then
held fixed across tool-equipped conditions; retrieval scores therefore
reflect within-split tuning. The released configuration is reconstructed
from retained drivers and optimisation outputs; the original server
deployment snapshot is unavailable.

\section{Cost--quality trade-off}\label{app:frontier}

\begin{figure}[h]
\centering
\includegraphics[width=\textwidth]{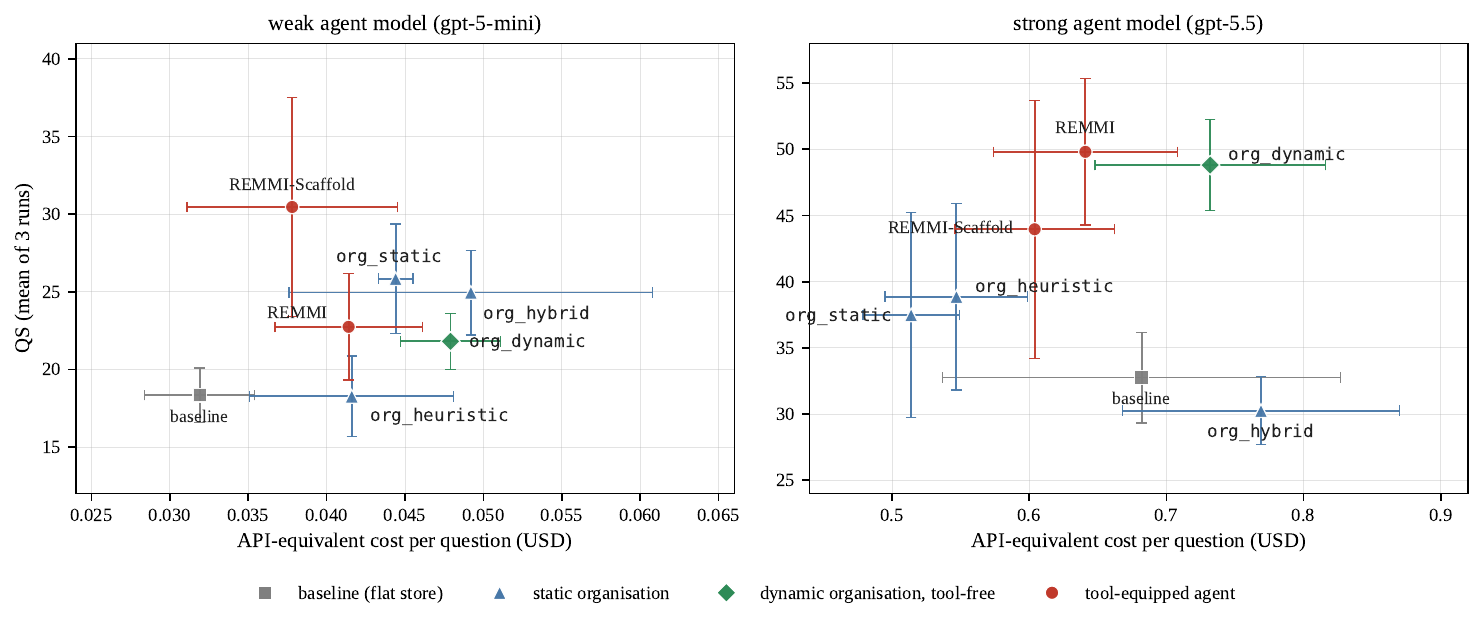}
\caption{Cost versus answer quality on ATM-Bench-Hard for the weak
(left) and strong (right) agent models; three-run means, $\pm$1\,sd on
both axes; cost is the API-equivalent price per question. Organisation
is nearly free at answer time (every system within ${\sim}1.5\times$ of
baseline cost), and on the strong model \textsc{REMMI},
\texttt{org\_dynamic}, and \textsc{REMMI-Scaffold} form one leading
cluster with overlapping error bars, which is why headline claims rest
on the paired win/loss analysis rather than mean gaps.}
\label{fig:frontier}
\end{figure}

\end{document}